\documentclass[conference]{IEEEtran}

\IEEEoverridecommandlockouts

\usepackage{cite}
\usepackage{amsmath,amssymb,amsfonts}
\usepackage{graphicx}
\usepackage{textcomp}
\usepackage{xcolor}
\usepackage{booktabs}
\usepackage[caption=false,font=footnotesize]{subfig}

\usepackage[normalem]{ulem}

\begin{document}

\title{A Miniature Hybrid-Actuated Soft Manipulator with FBG-Based Shape Sensing for Confined Medical Procedures}

\author{
Yumeng Cai\textsuperscript{\textdagger}, Lu Gan\textsuperscript{\textdagger}, Yunxiang Zhang, Xiaojie Wang and Yitong Zhou\textsuperscript{*}

\thanks{\textsuperscript{\textdagger} The two authors contributed equally to this work. This work was supported by the GuangDong Basic and Applied Basic Research Foundation under Grant No. 2026A1515010118, Guangzhou Municipal Science and Technology Project under Grant No. 2025A04J5281, and Guangdong S\&T Program (Grant No. 2026B0101110003). Yumeng Cai was with the Shien-Ming Wu School of Intelligent Engineering, South China University of Technology, Guangzhou, 510000, China and is now with the George W. Woodruff School of Mechanical Engineering, Georgia Institute of Technology, Atlanta, GA 30332, USA (e-mail: ycai395@gatech.edu). Lu Gan, Yunxiang Zhang and Yitong Zhou are with the Shien-Ming Wu School of Intelligent Engineering, South China University of Technology, Guangzhou, 510000, China (e-mail: wiganlu@mail.scut.edu.cn; 202264642372@mail.scut.edu.cn; zhouyitong@scut.edu.cn). Xiaojie Wang is with Institute of Advanced Manufacturing Technology, Hefei Institute of Physical Science, Chinese Academy of Sciences, Changzhou,213000, Jiangsu, China(e-mail: xjwang@iamt.ac.cn). \textit{Corresponding author: Yitong Zhou.}}

\thanks{Accepted for publication at the 2026 IEEE International Conference on Robotics and Biomimetics (ROBIO).}

\thanks{\copyright\ 2026 IEEE. Personal use of this material is permitted. Permission from IEEE must be obtained for all other uses, in any current or future media, including reprinting/republishing this material for advertising or promotional purposes, creating new collective works, for resale or redistribution to servers or lists, or reuse of any copyrighted component of this work in other works.}
}

\maketitle

\begin{abstract}
Miniature soft manipulators for confined medical procedures require compact actuation and reliable shape feedback. Here we present a miniature soft manipulator with six independently controlled actuation inputs that combines hybrid pneumatic-tendon actuation with fiber Bragg grating (FBG)-based shape sensing. The system is designed for potential applications in minimally invasive surgery and robot-assisted tracheal intubation. The manipulator adopts a dual-segment architecture comprising a pneumatic upper segment and a tendon-driven lower segment. Each segment contains three independently driven actuation units arranged circumferentially at $120^\circ$ intervals. To estimate its spatial configuration, we develop a two-segment piecewise constant-curvature model that reconstructs the centerline from two arc curvatures, two bending-plane rotation angles, and a correction angle. A decision-tree regression model maps six-channel FBG wavelength shifts to these shape-reconstruction parameters. Validation with an optical motion capture system and an FBG interrogator shows that the reconstructed centerline achieves an average error of 1.74~mm over the tested dataset. These results demonstrate the feasibility of integrating compact actuation and shape sensing in miniature soft manipulators for confined-space medical operations.
\end{abstract}


\section{Introduction}

Minimally invasive surgery (MIS) can reduce tissue trauma, postoperative pain, and recovery time compared with conventional open surgery. However, surgical access through narrow and tortuous anatomical pathways imposes stringent requirements on instrument size, flexibility, dexterity, and sensing capability \cite{runciman2019soft,zhu2021intelligent,dupont2022continuum}. Conventional rigid instruments offer limited access to deeply located targets and may exert excessive contact forces on surrounding tissues.

Soft and continuum manipulators provide a promising alternative because their compliant bodies can undergo large deformation and adapt to confined environments. Fiber-reinforced pneumatic actuation generates compliant, distributed deformation through chamber pressurization while external reinforcement constrains radial expansion. Tendon-driven actuation, by contrast, provides compact force transmission and directional bending control through routed tendons \cite{ferrandy2023modeling,rucker2011statics}. Other soft-actuation approaches, including twisted-and-coiled actuators with high-precision motion tracking, have also been explored for compact and controllable soft robotic motion \cite{gan2025soft_tca}. Recent miniature continuum and soft robotic systems have shown potential in biopsy, colonoscopy, vascular intervention, and other minimally invasive procedures \cite{wang2023miniature,li2021vine,vanlewen2023millimeter,mccandless2021sleeve}. Soft robotic systems have also been investigated for airway intervention and robot-assisted endotracheal intubation \cite{khan2023airway,qin2023intubation}.

Despite these advances, a single actuation mechanism often requires trade-offs among compactness, motion range, and controllability. Pneumatic actuators can generate compliant, distributed deformation, but they generally require external pressure regulation. Tendon-driven mechanisms provide direct directional control, but they can introduce friction, backlash, and localized loading. In the pneumatic segment developed in this study, external Kevlar reinforcement constrains radial expansion and converts chamber pressurization primarily into axial elongation. Equal chamber pressures extend the segment, whereas differential pressures generate directional bending. Tendons transmit tensile loads; equal tendon retraction shortens the tendon-driven segment, whereas differential retraction produces bending. These two mechanisms therefore provide complementary extension-dominated and contraction-dominated deformation modes. Related pneumatic--cable/tendon hybrid continuum robots have similarly combined pressure-driven deformation with cable or tendon actuation for directional steering, stiffness regulation, or length modulation \cite{luo2023hybrid,yang2025multisegment,ozdemir2026hybrid}.

Piecewise constant curvature (PCC) models are widely used for continuum manipulators because they represent spatial deformation efficiently with a small number of parameters \cite{rao2021model,renda2018cosserat}. For a serial hybrid manipulator, however, a single constant-curvature section cannot capture the distinct deformation of the pneumatic and tendon-driven segments. A multisegment model with intersegment orientation correction is therefore needed to reconstruct the complete centerline consistently.

Accurate shape sensing is essential for operating soft manipulators when direct visual observation is unavailable. Vision-based and electromagnetic tracking methods can provide spatial measurements, but they require external equipment and may be affected by occlusion, electromagnetic interference, or workspace constraints \cite{shi2017shape}. Fiber Bragg grating (FBG) sensors are compact, flexible, immune to electromagnetic interference, and suitable for embedded sensing in miniature medical instruments \cite{wang2016shape}. FBG-based sensors have been developed for distal force sensing in minimally invasive tissue palpation, vascular intervention, and catheter ablation, demonstrating their potential for compact surgical sensing applications \cite{gan2023fbg_force,gan2023biaxial_fbg,gan2024triaxial_fbg}. Recent studies have also applied FBG sensors to continuum-robot shape reconstruction and uncertainty-aware shape estimation \cite{hou2022fbg,schwarz2024uncertainty,jiang2025shape}. Nevertheless, fabrication variations, helical sensor routing, and coupled deformation under hybrid actuation can produce nonlinear relationships between wavelength shifts and spatial shape parameters, limiting the accuracy of purely analytical calibration models.

This study presents a miniature hybrid-actuated soft manipulator with integrated FBG-based shape sensing. The manipulator has an overall length of approximately 87~mm and an outer diameter of approximately 11~mm. It consists of serially connected tendon-driven and pneumatic segments and incorporates six FBG sensing channels. A two-segment PCC model represents the manipulator shape using two curvature parameters and three angular parameters. Synchronized optical motion-capture and FBG measurements are used to construct a data-driven mapping from wavelength shifts to the PCC shape parameters. The complete spatial centerline is then reconstructed from the estimated parameters.

The main contributions of this work are summarized as follows:
\begin{enumerate}
    \item A compact soft manipulator integrating pneumatic and tendon-driven actuation is developed. The pneumatic and tendon-driven segments provide elongation-dominated and shortening-dominated deformation modes, respectively.
    \item A two-segment PCC model is established to represent the coupled spatial deformation using five shape parameters.
    \item A six-channel FBG sensing system and a decision-tree-based regression method are developed to estimate the PCC parameters from wavelength-shift measurements and reconstruct the spatial centerline.
\end{enumerate}

The remainder of this paper is organized as follows. Section~II describes the actuator fabrication, actuation and sensing platform, FBG-to-shape mapping method, and two-segment PCC model. Section~III presents the experimental results and discusses the shape-sensing and reconstruction performance. Section~IV concludes the paper.

\section{Methodology}

\subsection{Actuator Fabrication Process}

The miniature soft manipulator was fabricated as a hybrid-actuated silicone continuum structure. The actuator comprises two serial segments: a 42~mm tendon-driven segment and a 45~mm pneumatic segment. The overall manipulator length is 87~mm. The outer diameter is approximately 11~mm, and a 2~mm central tool channel is reserved along the body. The pneumatic segment provides smooth elongation and bending through chamber inflation, whereas the tendon-driven segment provides compact directional steering through cable tension.

\begin{figure}[t]
    \centering
    \includegraphics[width=\linewidth, trim=2pt 2pt 2pt 2pt,clip]
    {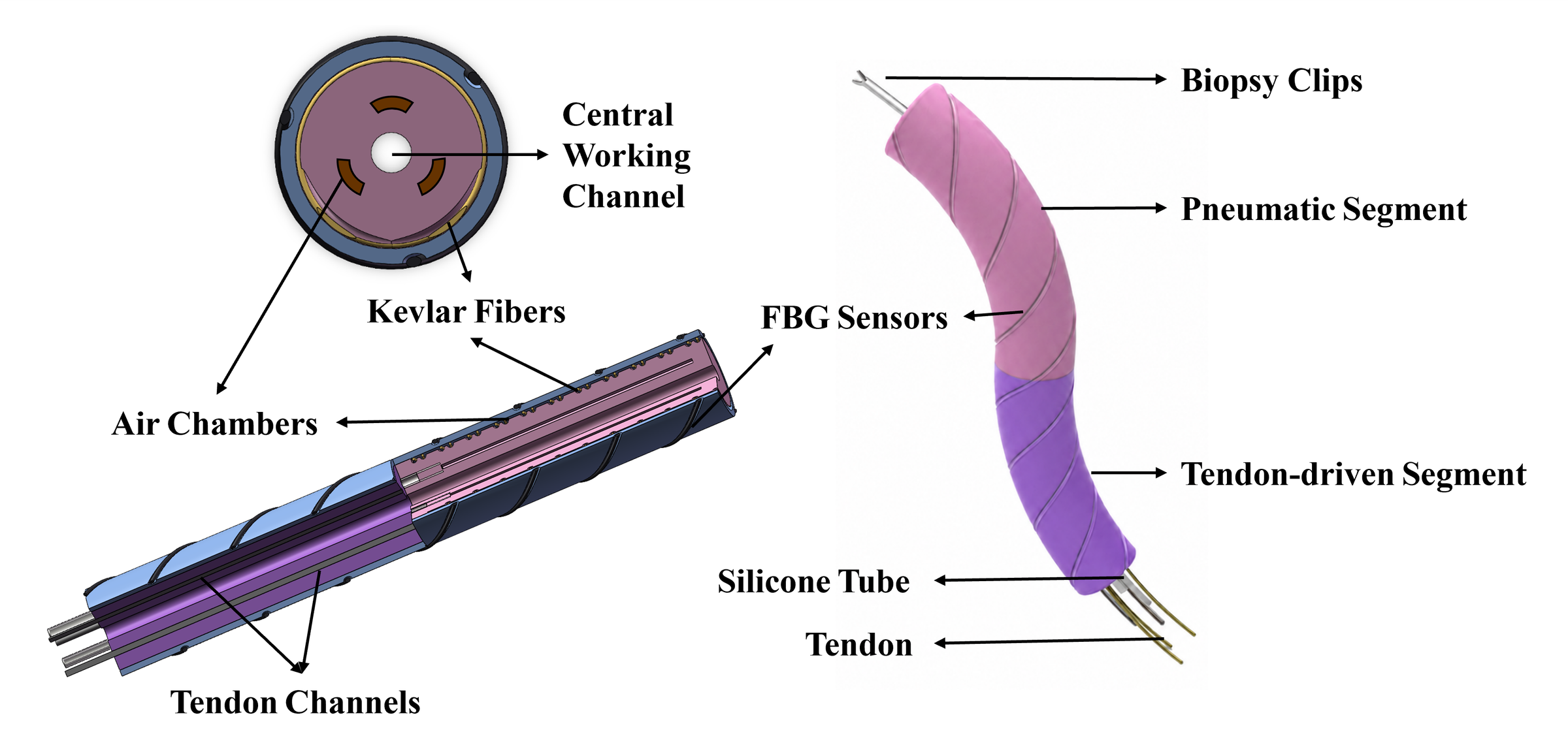}
    \caption{Final structure of the miniature hybrid-actuated soft manipulator with integrated FBG sensors.}
    \label{fig:actuator_structure}
\end{figure}

The pneumatic segment contains three independent air chambers uniformly distributed around the central axis at $120^\circ$ intervals. It was fabricated by first casting the inner chamber layer using a silicone mold. After curing, Kevlar fibers were wound along the double-helical grooves on the outer surface to constrain radial expansion and promote axial elongation during pressurization. The reinforced pneumatic core was then coated with silicone adhesive and integrally overmolded with the outer pneumatic layer and the tendon-driven segment to form a monolithic silicone body.

The tendon-driven segment contains three straight through-channels arranged circumferentially at $120^\circ$ intervals. Kevlar tendons were passed through these channels and anchored at the distal end of the tendon-driven segment, near the junction with the pneumatic segment. A central working lumen was also reserved along the manipulator body to allow the potential passage of surgical instruments or functional tools.

FBG sensors were integrated into the monolithic actuator body to measure deformation-induced wavelength shifts during actuation. The sensing fibers were arranged along the soft body and protected by silicone material to ensure strain transfer from the actuator to the FBG sensing elements. The final integrated structure, including the actuator body, air chambers, tendon channels, central tool channel, and FBG sensors, is shown in Fig.~\ref{fig:actuator_structure}.

\begin{figure}[t]
    \centering
    \includegraphics[width=\linewidth, trim=6pt 6pt 6pt 6pt,clip]{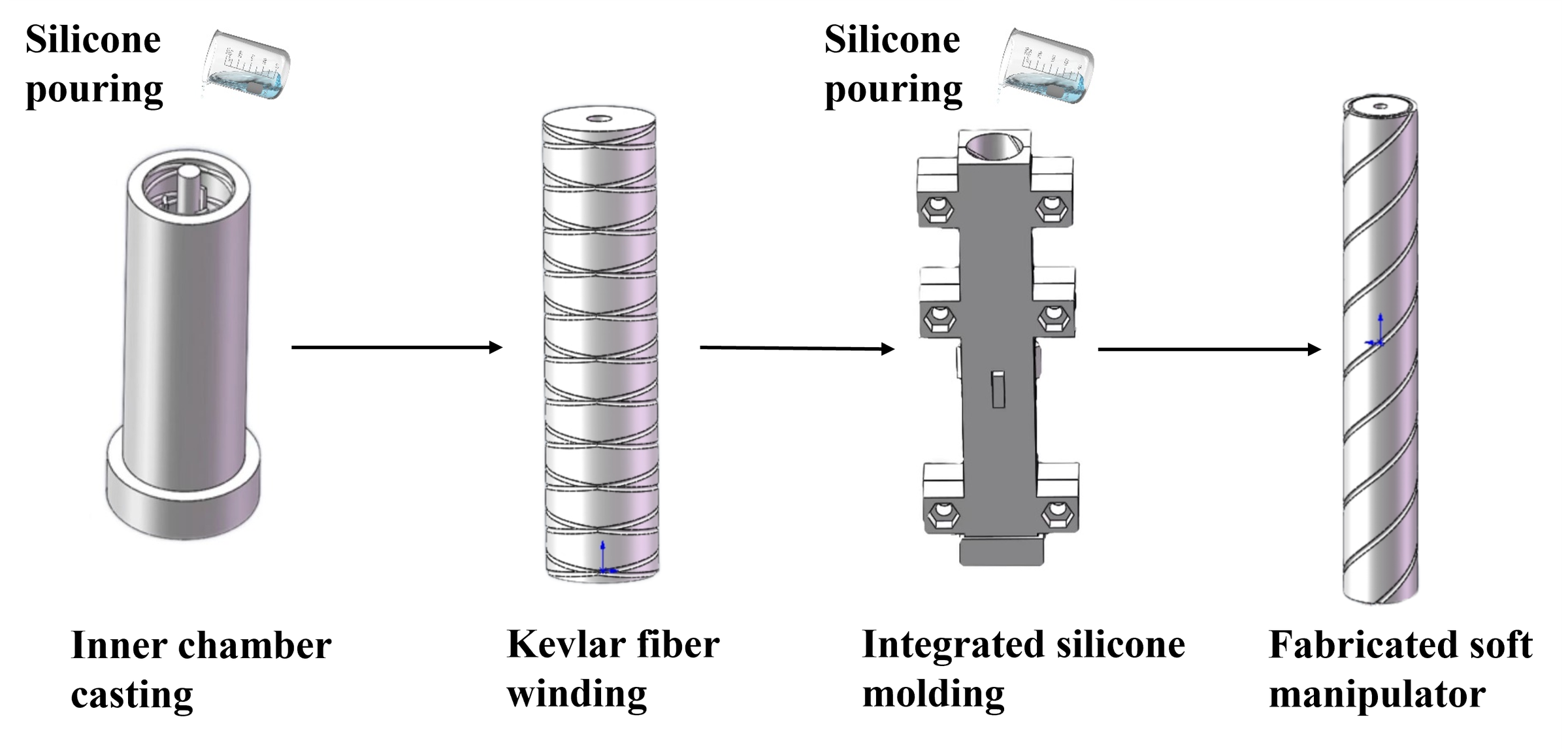}
    \caption{Fabrication process of the miniature hybrid-actuated soft manipulator.}
    \label{fig:fabrication_process}
\end{figure}

Fig.~\ref{fig:fabrication_process} shows the fabrication process of the miniature hybrid-actuated soft manipulator, including silicone casting, fiber winding, and final assembly.

\subsection{Assembly and Driving Principles}

After fabrication, the actuator was connected to the external actuation and sensing system. The three pneumatic chambers were connected to syringes through silicone tubes, and the chamber pressure was controlled by stepper motors that pushed or retracted the syringe plungers. The three Kevlar tendons passed through the straight tendon channels, were guided by pulleys, and were connected to independent motor-driven winding pulleys. The platform also included an FBG interrogator for wavelength-shift acquisition and an optical motion-capture system for reference shape measurement.

\begin{figure}[t]
    \centering
    \includegraphics[width=\linewidth, trim=6pt 10pt 6pt 6pt,clip]{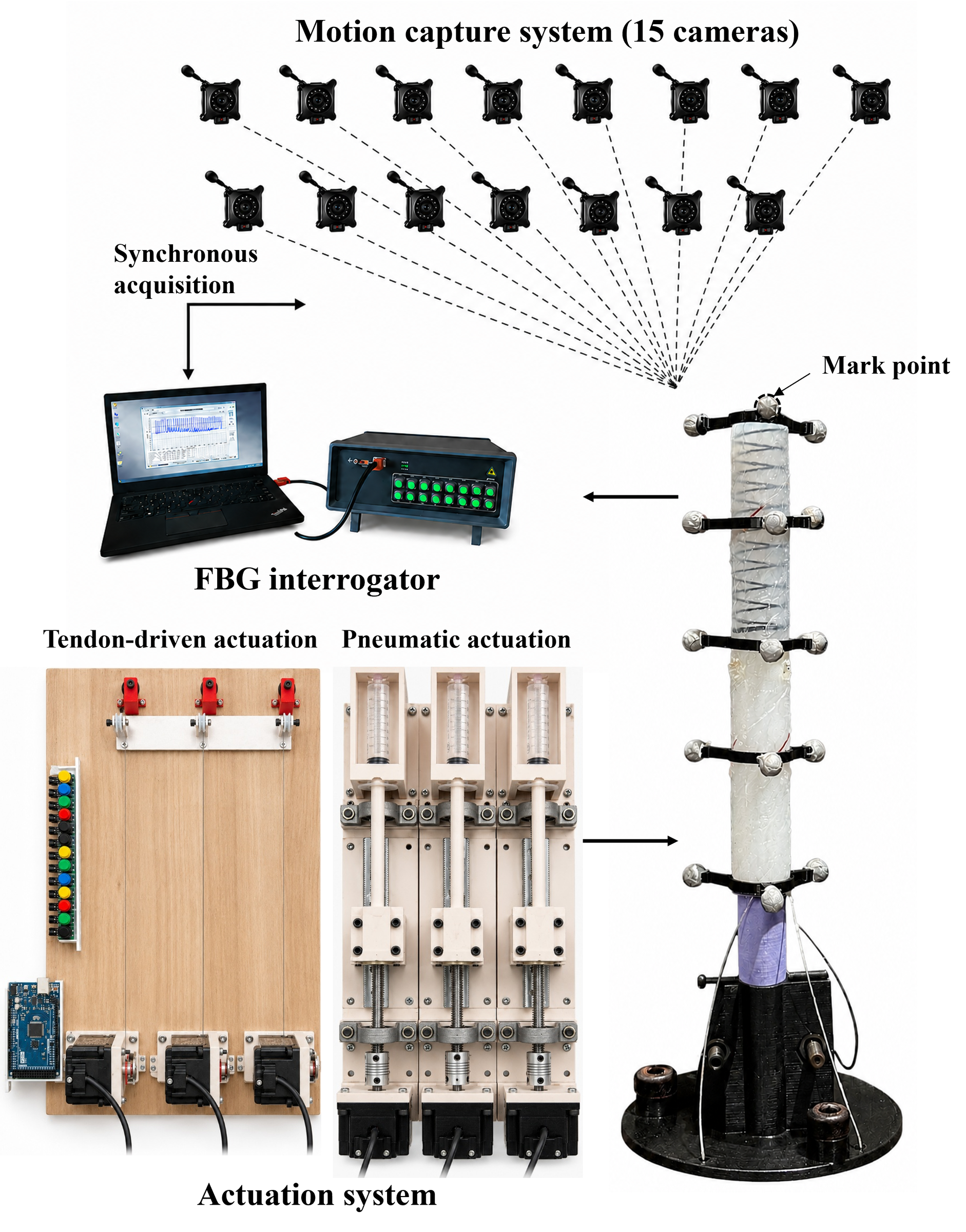}
    \caption{Experimental actuation and sensing system, including the tendon-driven actuation module, pneumatic actuation module, FBG interrogator, optical motion capture system, and the soft manipulator with reflective markers.}
    \label{fig:actuation_system}
\end{figure}

For the pneumatic segment, equal chamber pressurization mainly produces axial elongation, whereas differential pressurization generates bending toward the side opposite to the more pressurized chamber. For the tendon-driven segment, tendon pulling shortens the corresponding side and produces bending toward the pulled tendon. The actuation system provides six independently controlled inputs: three syringe-driven pneumatic inputs and three motor-driven tendon inputs. Here, independence refers to the ability to command each actuation input separately. These inputs generate spatial deformation through the combined actuation of the two segments. The overall actuation and sensing system is shown in Fig.~\ref{fig:actuation_system}.

\subsection{Two-Segment Shape Reconstruction Model}

\begin{figure}[t]
    \centering
    \subfloat[PCC parameter identification.\label{fig:pcc_identification}]{%
        \includegraphics[width=0.85\linewidth]
        {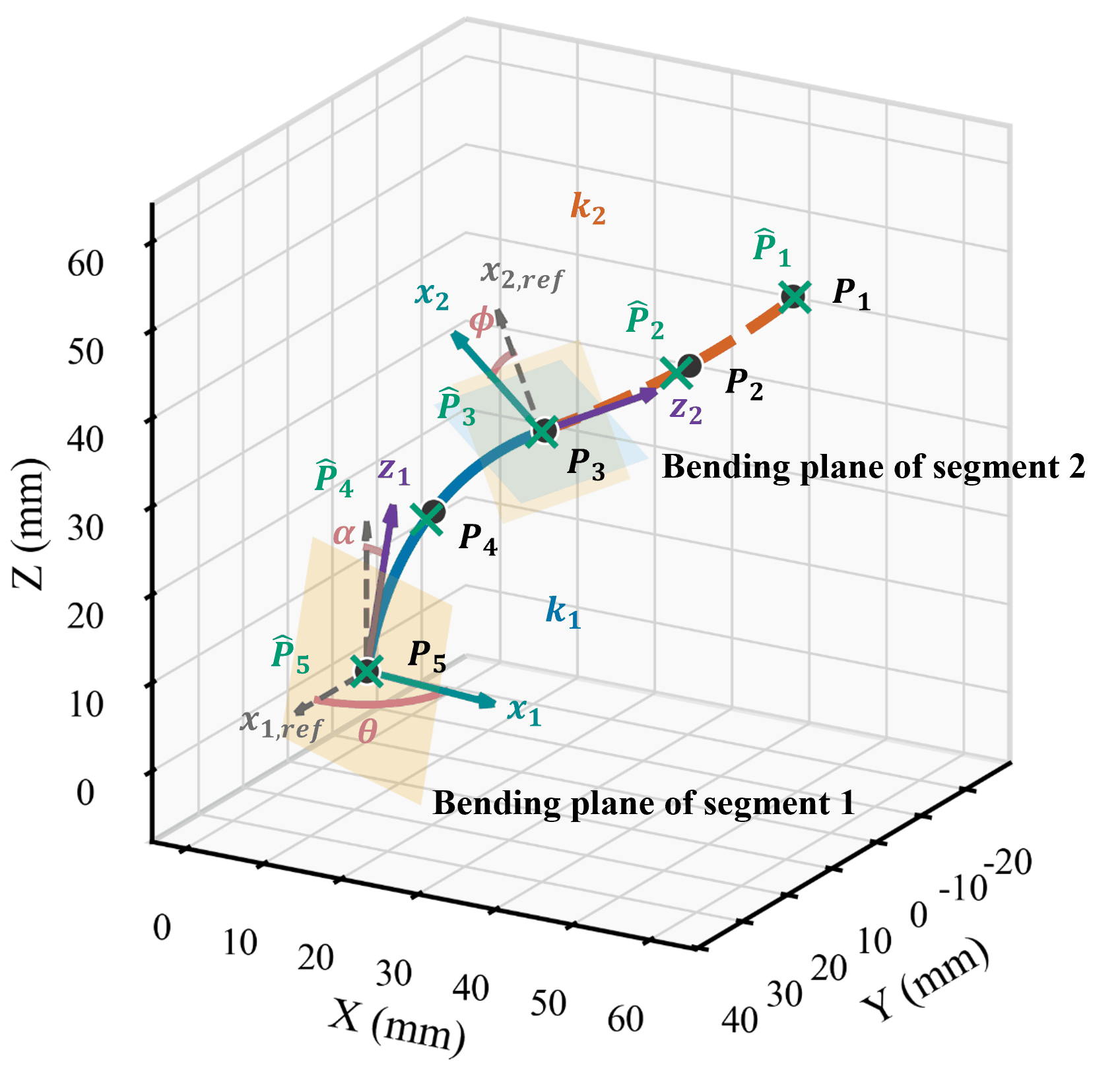}%
    }%
    \hfill
    
    \subfloat[Centerline reconstruction.\label{fig:pcc_reconstruction}]{%
        \includegraphics[width=0.85\linewidth]
        {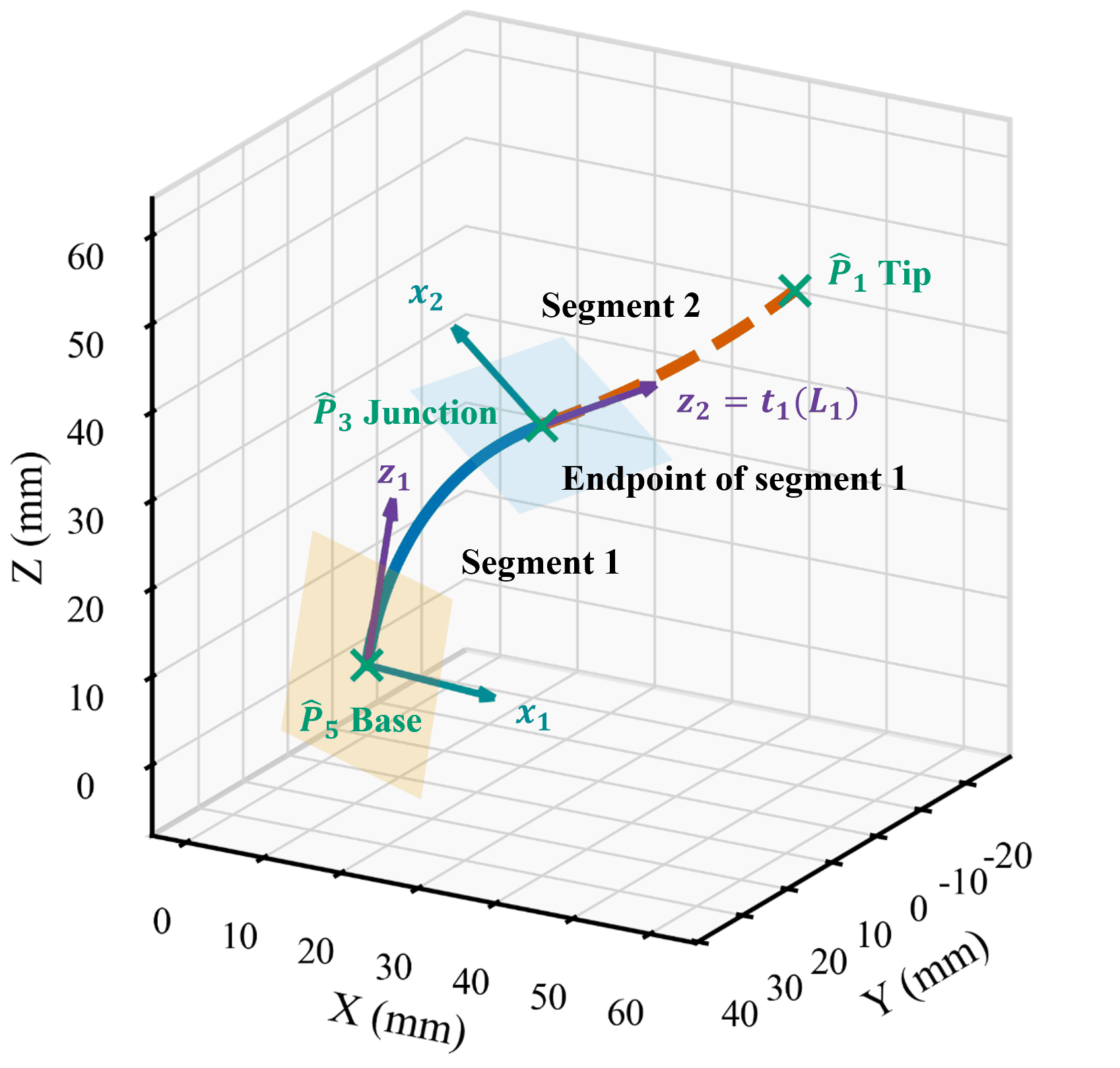}%
    }
    \caption{Two-segment PCC modeling procedure:
    (a) identification of the shape parameters from the
    motion-capture marker positions; and
    (b) centerline reconstruction from the identified PCC parameters.}
    \label{fig:pcc_model}
\end{figure}

The manipulator was modeled as two serial circular arcs under the piecewise constant curvature (PCC) assumption. The first arc represents the tendon-driven segment, whereas the second arc represents the pneumatic segment. The spatial shape is described by
\begin{equation}
    \boldsymbol{q}=[k_1,k_2,\theta,\phi,\alpha]^T,
\end{equation}
where $k_1$ and $k_2$ are the signed curvatures of the two segments, $\theta$ and $\phi$ define the bending-plane orientations, and $\alpha$ compensates for the initial tangent offset of the first segment. The modeling procedure consists of two stages:
\begin{equation}
    \{\mathbf{P}_i\}_{i=1}^{5}
    \xrightarrow{\text{parameter identification}}
    \boldsymbol{q}
    \xrightarrow{\text{centerline reconstruction}}
    \mathbf{p}(s),
\end{equation}
where $\mathbf{P}_i$ denotes the $i$th motion-capture marker position. The two stages are illustrated in Fig.~\ref{fig:pcc_model}.

\noindent\textit{1) PCC Parameter Identification from Motion-Capture Data:}
Five ordered centerline markers were used to identify the reference PCC parameters, as shown in Fig.~\ref{fig:pcc_identification}. Points $\mathbf{P}_3$, $\mathbf{P}_4$, and $\mathbf{P}_5$ were used to identify the circular arc of the tendon-driven segment, whereas $\mathbf{P}_1$, $\mathbf{P}_2$, and $\mathbf{P}_3$ were used for the pneumatic segment. The shared point $\mathbf{P}_3$ represents the junction between the two segments.

For each group of three marker positions, a bending plane and a circular arc were fitted in three-dimensional space. The curvature magnitude was calculated from the fitted circle radius:
\begin{equation}
    |k_i|=\frac{1}{r_i}, \qquad i=1,2,
\end{equation}
where $r_i$ is the radius of the corresponding fitted circle. To distinguish opposite bending directions, the signed curvature was defined as
\begin{equation}
    k_i=\frac{\sigma_i}{r_i},
    \qquad \sigma_i\in\{-1,+1\}.
\end{equation}

The first bending direction $\mathbf{x}_1$ was obtained from the plane fitted through $\mathbf{P}_3$, $\mathbf{P}_4$, and $\mathbf{P}_5$. The angle $\theta$ was defined as the signed rotation from the global reference direction $\mathbf{x}_{1,\mathrm{ref}}$ to $\mathbf{x}_1$ about the global longitudinal axis. The correction angle $\alpha$ describes the deviation between the nominal global longitudinal direction and the corrected initial tangent $\mathbf{z}_1$. This correction accounts for fabrication tolerances, marker-placement errors, and fitting deviations.

After reconstructing the first arc, its terminal tangent $\mathbf{t}_1(L_1)$ was calculated and assigned as the longitudinal axis of the second local frame:
\begin{equation}
    \mathbf{z}_2=\mathbf{t}_1(L_1).
\end{equation}
A reference direction $\mathbf{x}_{2,\mathrm{ref}}$ was then constructed in the plane normal to $\mathbf{z}_2$. The angle $\phi$ was defined as the signed rotation from $\mathbf{x}_{2,\mathrm{ref}}$ to the second bending direction $\mathbf{x}_2$ about $\mathbf{z}_2$. The resulting PCC-fitted positions $\hat{\mathbf{P}}_i$ are shown as green crosses in Fig.~\ref{fig:pcc_identification}.

\noindent\textit{2) Centerline Reconstruction from PCC Parameters:}
Once $\boldsymbol{q}$ is known, the complete spatial centerline can be reconstructed without further use of the motion-capture marker positions. For a constant-curvature segment with curvature $k$ and arc-length coordinate $s$, the local centerline is
\begin{equation}
\mathbf{p}_{\mathrm{cc}}(s,k)=
\begin{cases}
\left[
\dfrac{1-\cos(ks)}{k},\,
0,\,
\dfrac{\sin(ks)}{k}
\right]^T, & k\neq0,\\[8pt]
[0,\,0,\,s]^T, & k=0.
\end{cases}
\end{equation}

The first segment was reconstructed by rotating the local circular arc into the bending plane specified by $\theta$ and correcting its initial tangent using $\alpha$:
\begin{equation}
    \mathbf{p}_1(s)=
    \mathbf{R}_1(\theta,\alpha)
    \mathbf{p}_{\mathrm{cc}}(s,k_1),
    \qquad 0\leq s\leq L_1.
\end{equation}
Here, $\mathbf{R}_1(\theta,\alpha)$ defines the orientation of the first local frame.

The second local frame was placed at $\mathbf{p}_1(L_1)$, with its longitudinal axis aligned with $\mathbf{t}_1(L_1)$. The relative rotation $\phi$ was then applied about this tangent to obtain the second bending plane. The second segment was reconstructed as
\begin{equation}
    \mathbf{p}_2(s)=
    \mathbf{p}_1(L_1)+
    \mathbf{R}_2(\theta,\phi,\alpha)
    \mathbf{p}_{\mathrm{cc}}(s,k_2),
    \qquad 0\leq s\leq L_2,
\end{equation}
where $\mathbf{R}_2(\theta,\phi,\alpha)$ transforms the second local arc into the terminal frame of the first segment.

In this study, the segment arc lengths were set to
\begin{equation}
    L_1=42~\mathrm{mm},
    \qquad
    L_2=45~\mathrm{mm}.
\end{equation}
The complete centerline was obtained by concatenating $\mathbf{p}_1$ and $\mathbf{p}_2$, as illustrated in Fig.~\ref{fig:pcc_reconstruction}. Because the initial position and tangent of the second arc coincide with the terminal position and tangent of the first arc, positional and tangential continuity are maintained at the segment junction. During FBG-based inference, the predicted parameter vector $\hat{\boldsymbol{q}}$ was substituted into the same PCC model to generate the estimated spatial centerline.

\subsection{FBG-to-Shape Parameter Mapping}

FBG sensors were integrated with the manipulator to measure deformation-induced wavelength shifts. The six-channel FBG wavelength-shift vector is defined as
\begin{equation}
    \Delta \boldsymbol{\lambda}
    =
    [\Delta \lambda_1,\Delta \lambda_2,\Delta \lambda_3,
    \Delta \lambda_4,\Delta \lambda_5,\Delta \lambda_6]^T .
\end{equation}

During data collection, the FBG interrogator and motion-capture system were synchronized. A total of 31,107 acquisition frames were collected under different pneumatic and tendon-driven actuation states. Each frame contained six-channel FBG wavelength shifts and the corresponding motion-capture marker positions. The marker positions were fitted using the two-segment PCC model to obtain the reference shape-parameter vector $\boldsymbol{q}$.

The paired dataset was therefore constructed as
\begin{equation}
    \{(\Delta \boldsymbol{\lambda}_i,\boldsymbol{q}_i)\}_{i=1}^{N}.
\end{equation}

\begin{figure}[t]
    \centering
    \includegraphics[width=\linewidth,trim=4pt 4pt 4pt 4pt,clip]{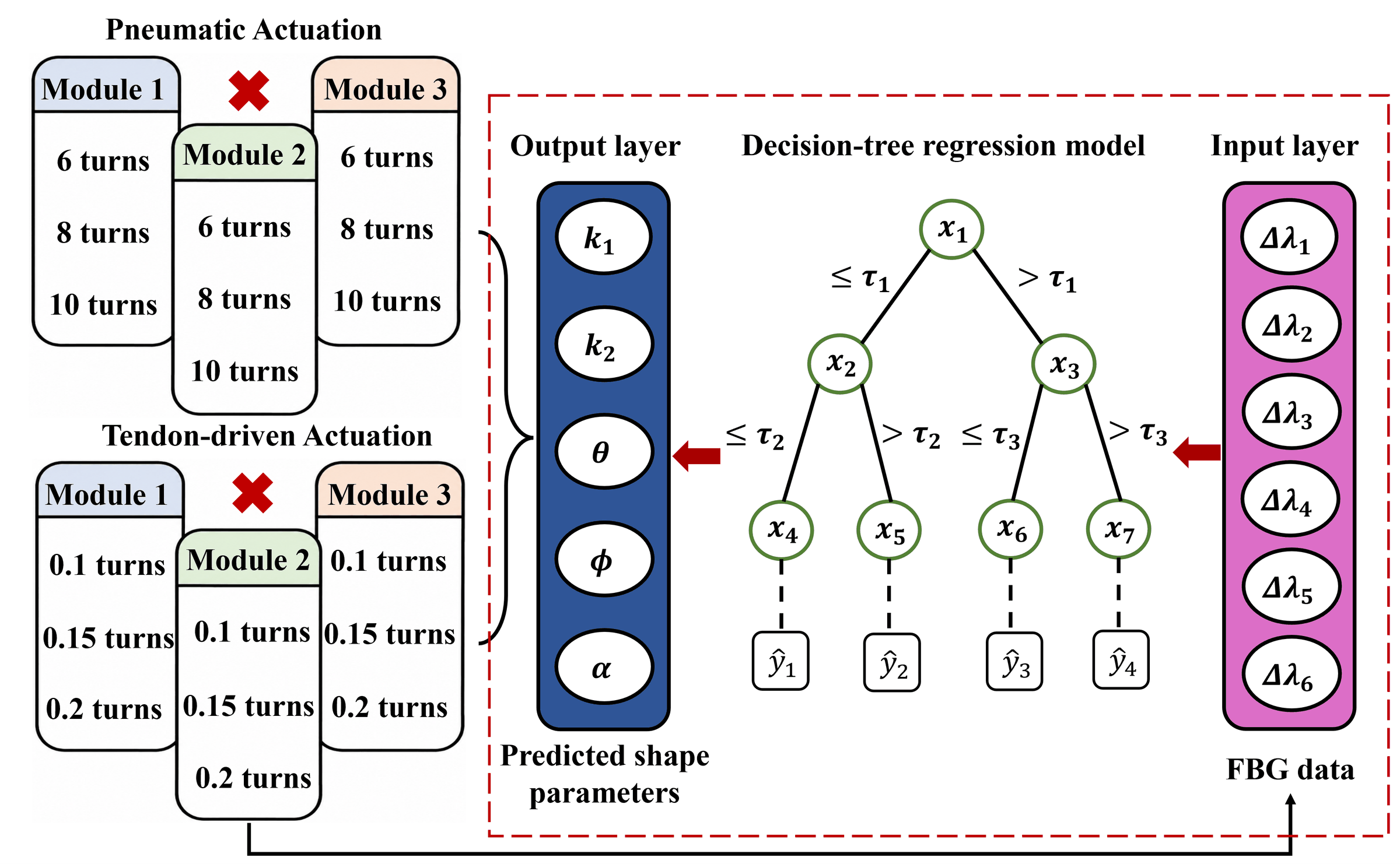}
    \caption{Prediction process for FBG-to-shape parameter mapping. The manipulator was driven under different pneumatic and tendon-driven actuation states, and the synchronized FBG wavelength shifts were mapped to the PCC shape parameters $k_1$, $k_2$, $\theta$, $\phi$, and $\alpha$.}
    \label{fig:prediction_process}
\end{figure}

The overall prediction process is illustrated in Fig.~\ref{fig:prediction_process}. Different actuation states were applied to generate representative manipulator deformations. The corresponding FBG wavelength shifts were used as sensing inputs, while the PCC parameters $k_1$, $k_2$, $\theta$, $\phi$, and $\alpha$ served as the target shape labels.

A decision-tree regression model was trained to map the FBG wavelength shifts to the shape parameters:
\begin{equation}
    \hat{\boldsymbol{q}} = f(\Delta \boldsymbol{\lambda}).
\end{equation}

The dataset was divided into training and test sets at a ratio of 70\% and 30\%, respectively. The regression model was implemented in MATLAB using the fitrtree function, with a minimum leaf size of five samples. Node splitting was based on minimizing the mean squared error.

During inference, the predicted parameters $\hat{\boldsymbol{q}}$ were substituted into the two-segment PCC model to reconstruct the full spatial centerline of the manipulator.

\section{Results and Discussion}

\subsection{Measured Shape Dataset}

The spatial deformation dataset of the soft manipulator was collected using the optical motion-capture system. Fifteen reflective markers were attached along the actuator body and divided into five marker groups, with each group containing three markers. For each group, the centroid of the triangular marker arrangement was calculated and used as one measured centerline point. The five centerline points were then expressed relative to the proximal base point and connected sequentially from the base to the distal side to visualize the measured shape coverage.

\begin{figure}[t]
    \centering
    \includegraphics[width=\linewidth]{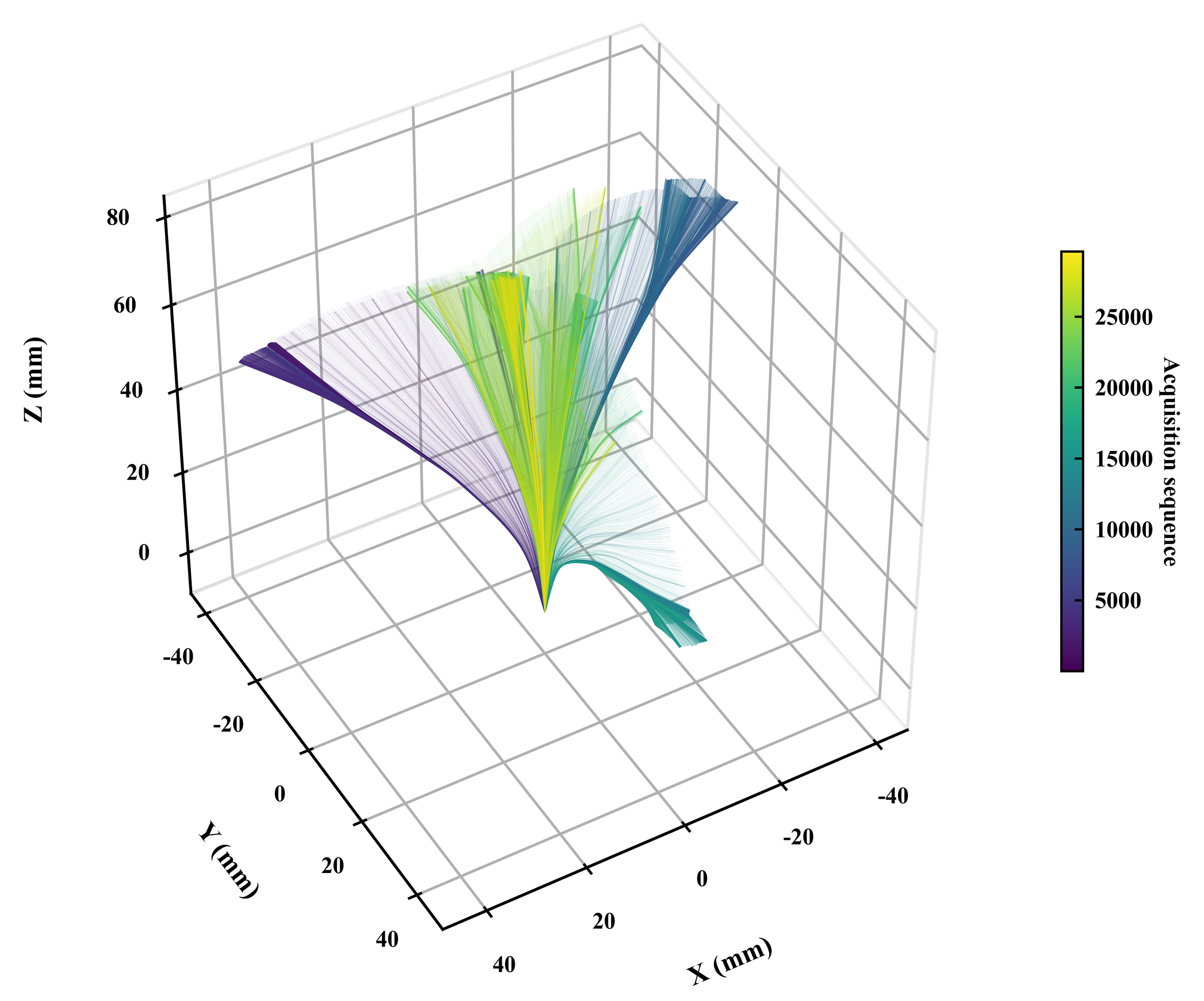}
    \caption{Measured centerline shapes of the soft manipulator over the acquisition sequence. Five centerline points were derived from five marker groups and registered with respect to the proximal base point. The color indicates the acquisition sequence.}
    \label{fig:measured_centerline_shapes}
\end{figure}

Fig.~\ref{fig:measured_centerline_shapes} shows the measured centerline shapes over the acquisition sequence. The hybrid-actuated soft manipulator produced diverse three-dimensional bending configurations under different pneumatic and tendon-driven inputs. The measured shape distribution covered multiple bending directions and curvature magnitudes, providing a representative dataset for PCC parameter fitting and FBG-based shape-sensing evaluation.

\subsection{FBG Response Characterization}

The synchronized FBG and motion-capture data were analyzed to relate the FBG wavelength shifts to the PCC shape parameters. For each acquisition frame, the measured centerline points obtained from the marker groups were fitted using the two-segment PCC model. This fitting yielded two curvature parameters, $k_1$ and $k_2$, and three angular parameters, $\theta$, $\phi$, and $\alpha$.

\begin{figure}[t]
    \centering
    \includegraphics[width=\linewidth]{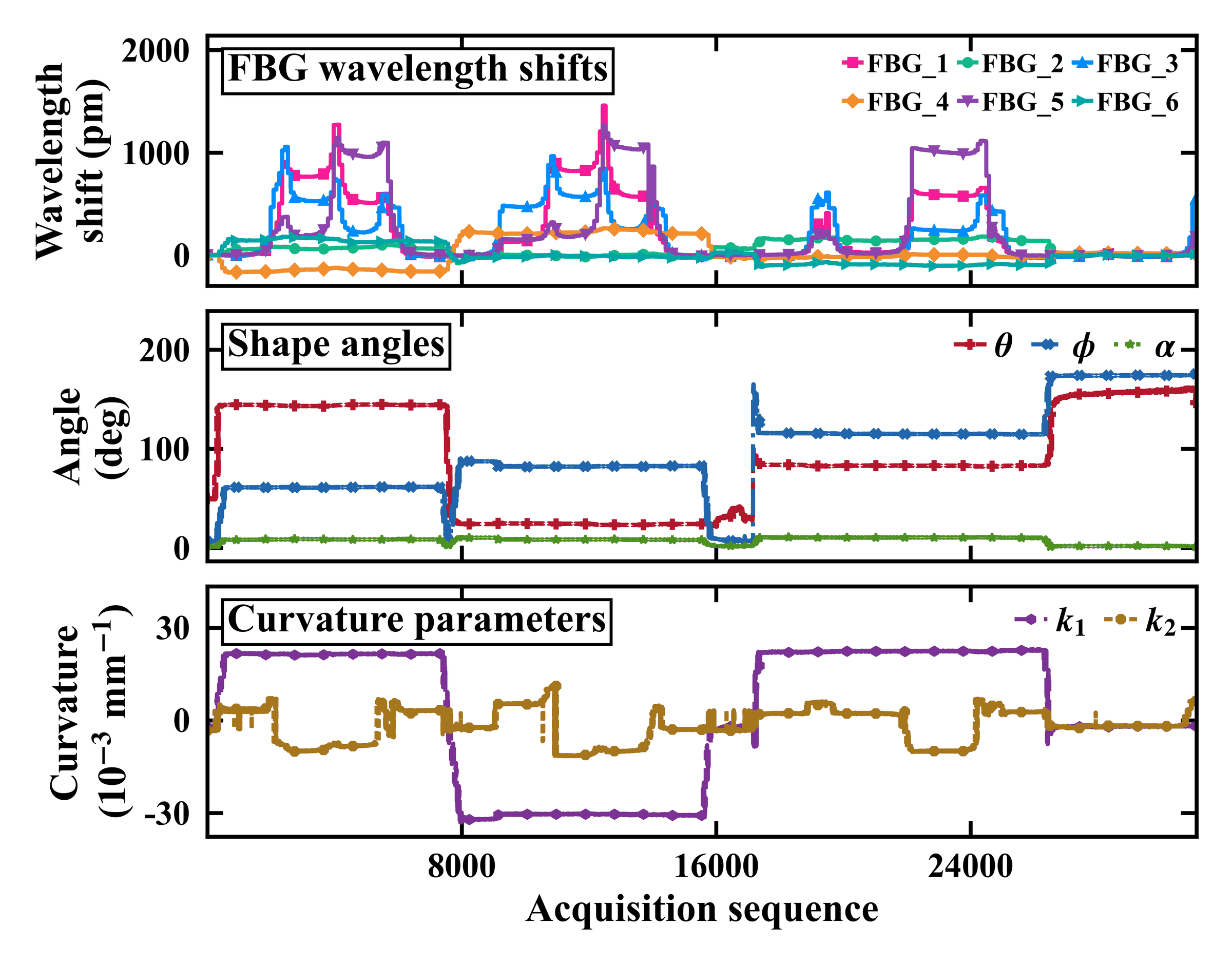}
    \caption{Mapping relationship between the soft-actuator shape parameters and the FBG wavelength shifts. The top panel shows the six-channel FBG wavelength shifts, while the middle and bottom panels show the corresponding angular parameters and curvature parameters obtained from the two-segment PCC fitting model.}
    \label{fig:wavelength_mapping}
\end{figure}

Fig.~\ref{fig:wavelength_mapping} shows the six-channel FBG wavelength shifts and the corresponding PCC parameters. The FBG signals varied distinctly across deformation states and changed consistently with the curvature and angular parameters. These responses indicate that the six-channel FBG measurements encode information about the manipulator shape. The wavelength-shift vector was therefore used as the input to the data-driven mapping model, while the PCC parameters served as the reference labels.

\subsection{PCC-Based Shape Reconstruction and Error Analysis}

The shape reconstruction performance was evaluated on the test sequence used for point-wise reconstruction error analysis. For each acquisition frame, the corresponding PCC parameters were used to reconstruct the spatial centerline of the soft manipulator. These parameters included two curvatures, $k_1$ and $k_2$, and three angular parameters, $\theta$, $\phi$, and $\alpha$. Specifically, the PCC parameters used for the reconstruction and error analysis below were predicted from the measured FBG wavelength shifts using the trained decision-tree regression model, rather than fitted directly to the motion-capture measurements.

\begin{figure}[!t]
    \centering
    \subfloat[]{%
        \includegraphics[height=0.24\textheight,keepaspectratio]{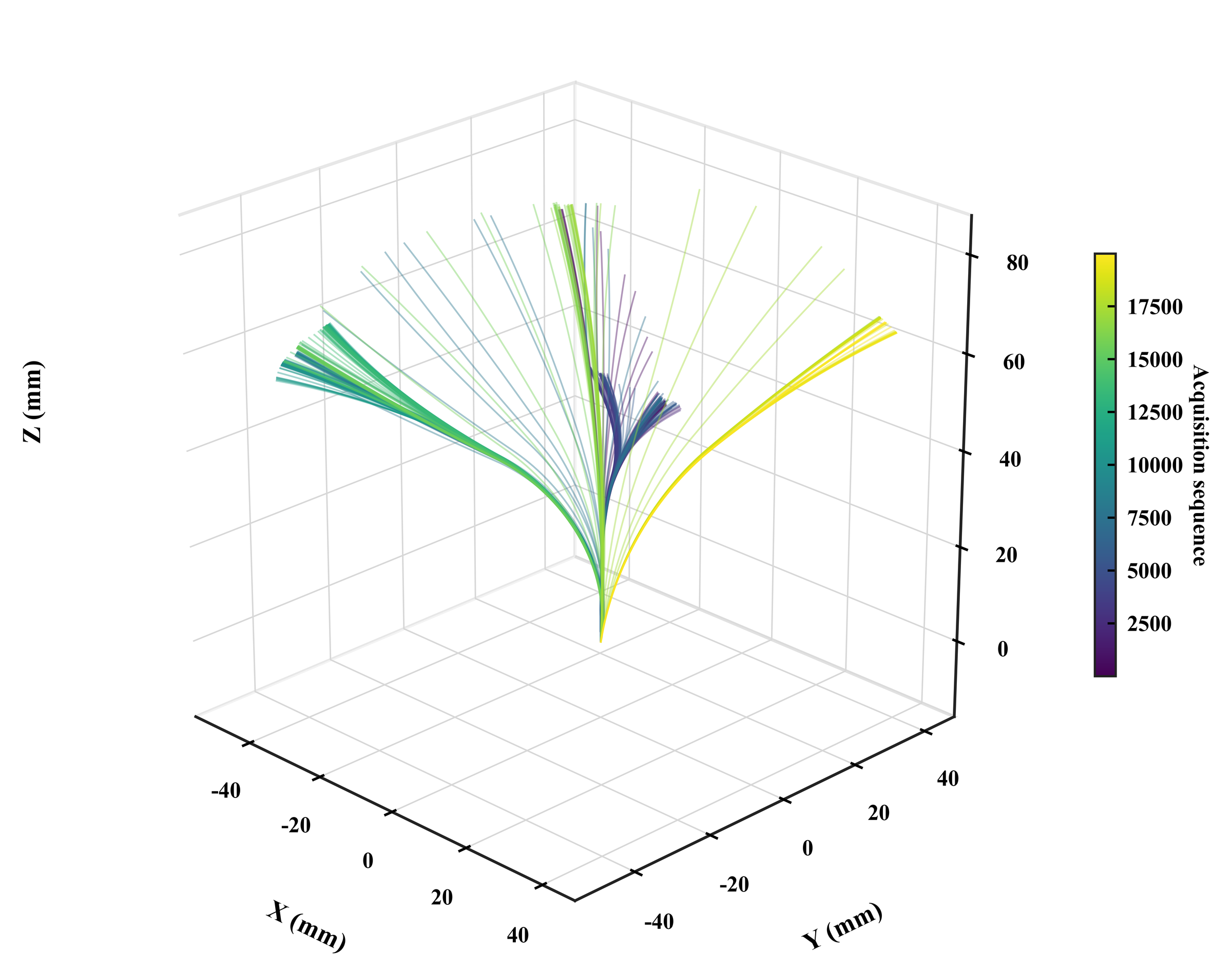}
        \label{fig:test_shape_reconstruction}
    }

    \vspace{0.5mm}

    \subfloat[]{%
        \includegraphics[height=0.16\textheight,keepaspectratio]{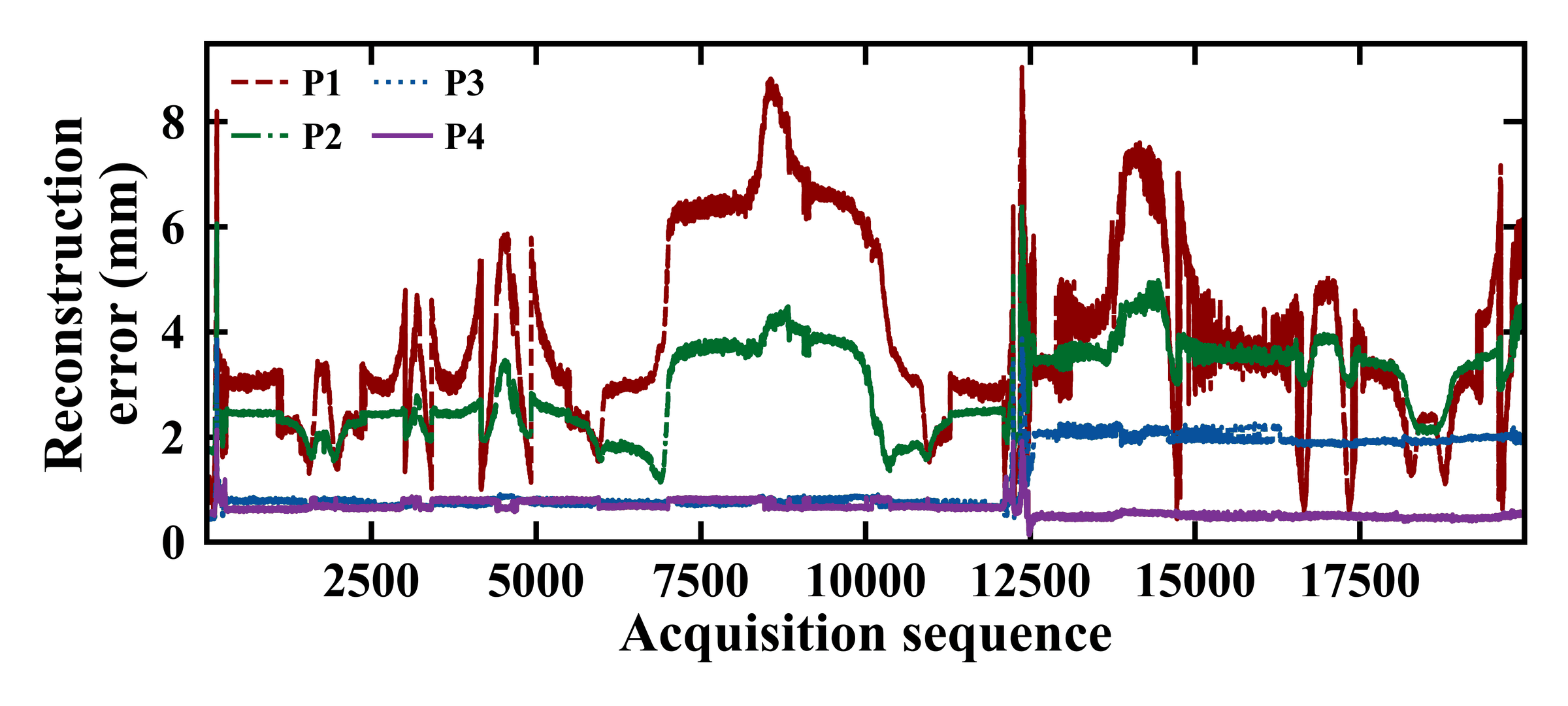}
        \label{fig:point_error_sequence}
    }

    \caption{PCC-based shape reconstruction and point-wise reconstruction errors on the test sequence. (a) Shape reconstruction using the PCC parameters $k_1$, $k_2$, $\theta$, $\phi$, and $\alpha$. (b) Reconstruction errors of different marker points over the same acquisition sequence.}
    \label{fig:pcc_reconstruction_results}
\end{figure}

Fig.~\ref{fig:test_shape_reconstruction} shows the reconstructed manipulator shapes obtained from the PCC parameters over the test sequence. The reconstructed shapes covered multiple bending directions and curvature magnitudes. This result indicates that the two-segment PCC model can represent the major spatial deformation patterns of the hybrid-actuated soft manipulator.

The reconstruction error was evaluated by comparing each reconstructed point with its corresponding measured centerline point obtained from the marker groups. The Euclidean distance between the two points was used as the point-wise reconstruction error. Fig.~\ref{fig:point_error_sequence} shows the errors of Points 1--4 over the test sequence. Point 5 is not shown because it is the proximal base point used as the reconstruction origin after coordinate registration, giving zero error by construction. The distal-side points showed larger errors, as expected, because PCC fitting and parameter-estimation errors accumulate along the serial segments.

Overall, these results indicate that the PCC parameterization provides a compact geometric representation of the manipulator shape. They also support its use in evaluating the FBG-based shape-sensing framework.

\section{Conclusion}

This paper presented a miniature hybrid-actuated soft manipulator with integrated FBG-based shape sensing for confined medical operation scenarios. The manipulator combines a pneumatic segment and a tendon-driven segment, enabling spatial bending through six independently controlled actuation inputs. A two-segment PCC model was used to represent the manipulator centerline with two curvature parameters and three angular parameters.

Experimental results showed that the measured shape dataset covered diverse three-dimensional deformation patterns. The synchronized FBG wavelength shifts showed clear correspondence with the PCC shape parameters, supporting the feasibility of FBG-based compact shape sensing. The centerlines reconstructed from the FBG-predicted PCC parameters achieved an overall mean reconstruction error of 1.74~mm relative to the motion-capture-derived centerline points over the evaluated dataset.

Future work will focus on improving the robustness of the FBG-to-shape mapping model, increasing reconstruction accuracy near the distal side, and integrating closed-loop control for real-time manipulation in constrained environments.

\bibliographystyle{IEEEtran}
\bibliography{references}

\end{document}